%% file: main.tex
\documentclass[10pt,conference]{IEEEtran}
\IEEEoverridecommandlockouts

\usepackage{cite}
\usepackage{amsmath,amssymb,amsfonts}
\usepackage{graphicx}
\usepackage{booktabs}
\usepackage{textcomp}
\usepackage{xcolor}
\usepackage{comment}
\usepackage{tikz}
\usepackage{ragged2e}

\usepackage[pagebackref=true,breaklinks=true,letterpaper=true,colorlinks,linkcolor=blue,bookmarks=false]{hyperref}
\newcommand{\coolname}{\textit{ViRaD}}

\usepackage[capitalise]{cleveref}
\usepackage{balance}

\crefname{figure}{Fig.}{Figs.}
\Crefname{figure}{Fig.}{Figs.}
\crefname{table}{Table}{Tables}
\Crefname{table}{Table}{Tables}
\crefname{section}{Section}{Sections}
\Crefname{section}{Section}{Sections}

\usepackage{tabularx}

\usepackage[table]{xcolor}

\newcommand{\etal}{\emph{et~al.}}

\graphicspath{{Figures/}}

\usepackage{url}
\makeatletter
\def\url@leostyle{\@ifundefined{selectfont}{\def\UrlFont{\sf}}{\def\UrlFont{\small\ttfamily}}}
\makeatother

\usepackage{makecell}

\usepackage{pifont}
\newcommand{\cmark}{\ding{51}}
\newcommand{\xmark}{\ding{55}}

\makeatletter
\@ifundefined{l@en}{%
  \@ifundefined{l@english}{}{\expandafter\let\csname l@en\endcsname\l@english}%
}{}
\makeatother

\definecolor{revcolor}{RGB}{0,0,0}
\newcommand{\rev}[1]{{\color{revcolor}#1}}

\newlength{\copyrightleft}
\begin{document}
\bstctlcite{IEEEexample:BSTcontrol}

\title{ViRaD: Learning 4D Radar Semantics from Vision Foundation Model with Geometric Consistency \\
}

\author{\IEEEauthorblockN{\rev{Samuel Harding\textsuperscript{1,3},
Abdelwahed Khamis\textsuperscript{1,2},
Sagun Singh Shrestha\textsuperscript{1},
Saimunur Rahman\textsuperscript{1},
Peyman Moghadam\textsuperscript{1,2,3}}}
\IEEEauthorblockA{\rev{\textsuperscript{1}CSIRO Robotics, Australia \quad \texttt{firstname.lastname@csiro.au}}}
\IEEEauthorblockA{\rev{\textsuperscript{2}Queensland University of Technology, Australia \quad \texttt{firstname.lastname@qut.edu.au}}} \IEEEauthorblockA{\rev{\textsuperscript{3}The University of Queensland, Australia \quad \texttt{firstname.lastname@uq.edu.au}}}}

\maketitle

\begin{tikzpicture}[remember picture,overlay]
\node[
    anchor=south west,
    text width=\textwidth,
    inner xsep=0pt,
    inner ysep=0pt,
    align=center,
    font=\fontsize{8.4}{8.5}\selectfont
] at ([xshift=\copyrightleft,yshift=0.25in]current page.south west) {%
    \noindent\centering
    \textcopyright~2027 IEEE. Personal use of this material is permitted.
    Permission from IEEE must be obtained for all other uses, in any current
    or future media, including reprinting/republishing this material for
    advertising or promotional purposes, creating new collective works,
    for resale or redistribution to servers or lists, or reuse of any
    copyrighted component of this work in other works.
};
\end{tikzpicture}

\begin{abstract}

4D radar is attractive for robust perception under adverse weather and lighting, particularly when radar-only inference is required. Yet learning per-point semantics is difficult because radar point clouds are sparse and noisy, while annotations are scarce. Synchronized camera images provide dense training-time supervision without requiring vision at inference, motivating the transfer of vision foundation model representations to radar. However, we show that direct point-to-pixel distillation fails to outperform training from scratch, even when pre-training is scaled across multiple datasets. The key challenge is geometric inconsistency: a projected radar return may not correspond to the image region depicting the same physical surface, resulting in unreliable visual supervision. We present ViRaD, the first framework to distil a vision foundation model into 4D radar at per-point granularity. ViRaD combines a point-preserving sparse radar backbone with a geometric consistency filter that uses monocular metric depth to reject unreliable radar-image correspondences during pre-training. Across View-of-Delft and MAN TruckScenes datasets, ViRaD consistently improves radar-only semantic segmentation and exceeds fully supervised baselines while using only half of the labelled data.

\end{abstract}


\input{Sections/introduction}

\input{Sections/related_work}

\input{Sections/method}

\input{Sections/experiments}

\newpage

\input{Sections/conclusion}

\section*{Acknowledgment}
The authors acknowledge support from CSIRO's Generative AI
for Radar Self-Supervised Learning project in partnership
with Boeing.

\balance{}

\bibliographystyle{IEEEtran}
\bibliography{refs}

\end{document}

%% file: Sections/introduction.tex
\section{Introduction}
\label{sec:introduction}

Radar is a critical sensor modality for autonomous vehicles, 
offering robust sensing capabilities in adverse weather and lighting conditions
\cite{bilik_comparative_2023,barnes_oxford_2020,peng_4d_2025}. 
However, radar data is inherently sparse and noisy
\cite{fan_4d_2024}, posing a challenge
for learning rich representations directly from radar inputs. 
Supervised learning has been applied to radar on
a range of tasks (including place recognition \cite{kim_hercules_2025,peng_transloc4d_2024},
semantic segmentation \cite{yang_mkfusion_2026} and object detection \cite{bang_radardistill_2024}),
but the limited scale of labeled datasets constrains the performance of purely radar-based models,
as does the sparsity of the radar signal itself.

Recent radar and vision fusion methods~\cite{yang_mkfusion_2026} have demonstrated that dense visual representations can complement sparse radar geometry and improve perception performance. However, these approaches typically require manually annotated training data and access to both radar and camera measurements at inference. Reliance on vision at deployment is undesirable under the adverse conditions in which radar is most valuable~\cite{bilik_comparative_2023}. Radar-only inference can also be preferable for computational efficiency, sensor availability, and system robustness.
These observations suggest an alternative role for vision: rather than requiring camera measurements at inference, visual representations can provide privileged supervision during radar training. Prior work shows that radar-only models can benefit from multimodal supervision during training~\cite{ma_licrocc_2025}.
Image-to-point cloud distillation 
\cite{sautier_image--lidar_2022,puy_three_2023,liu_segment_2023,tolid2026} extends this idea to large-scale LiDAR representation learning, using a frozen vision teacher to supervise a point cloud student without manual annotations or camera input at inference. This paradigm is appealing for radar because driving datasets commonly provide synchronized and calibrated radar-camera observations, while radar annotations remain comparatively scarce.

However, directly transferring image-to-LiDAR distillation to radar is not effective. We find that applying existing point-to-pixel distillation strategies~\cite{sautier_image--lidar_2022,puy_three_2023,liu_segment_2023} directly to radar does not improve the learned radar representation and can instead degrade downstream performance. Increasing the scale and diversity of pre-training data alone does not resolve this problem, as shown in Section~\ref{sec:experiments}.

The key challenge is geometric consistency between radar returns and their projected image locations. Point-to-pixel distillation assigns each radar return the visual feature at its projected pixel, implicitly assuming that both measurements correspond to the same physical surface. This assumption is generally reasonable for accurately calibrated LiDAR and camera systems~\cite{tolid2026}, but it is substantially weaker for radar. Limited angular resolution and unreliable elevation estimates can displace projected radar returns from their corresponding image regions. In addition, multi-path propagation and material penetration can produce radar returns that do not correspond to the visible surface along the projected camera ray. Consequently, a geometrically valid radar projection may still provide semantically incorrect visual supervision. Such correspondences can pull radar features toward unrelated visual semantics and degrade the learned representation.

To address this challenge, we introduce, \coolname{}, a framework for per-point vision-to-radar distillation. To the best of our knowledge, \coolname{} is the first framework to distill a vision foundation model into 4D radar at per-point granularity. \rev{MKFusion~\cite{yang_mkfusion_2026} already combines depth-aware radar-camera fusion with LiDAR-to-radar distillation; our claim concerns per-point distillation from a frozen vision foundation model without radar annotations.} The framework addresses two characteristics that distinguish radar from LiDAR-based distillation. First, radar point clouds are substantially sparser, requiring a representation that preserves individual radar returns while efficiently capturing spatial context. We therefore introduce a point-preserving sparse pillar backbone that produces one feature for every radar return. Second, radar-image correspondences are not always geometrically reliable. ViRaD uses a frozen monocular metric depth model to evaluate the consistency between each radar return and its projected image location. Correspondences whose camera-axis depth is inconsistent with the predicted scene depth are excluded from the distillation objective.

The geometric consistency mechanism is used only during pre-training. After distillation, the vision teacher, depth model, projection operation, and consistency filter are removed. The resulting model therefore operates using radar alone at inference. Experiments on View-of-Delft and MAN TruckScenes datasets demonstrate that geometric consistency is critical for effective vision-to-radar transfer. On View-of-Delft, filtering improves multi-dataset pre-training from 29.1 to 31.8 mIoU, exceeding the 29.7 mIoU supervised baseline. ViRaD also improves representation quality and label efficiency on MAN TruckScenes and \rev{achieves competitive radar-only semantic segmentation on View-of-Delft}.
Our main contributions are as follows:
\begin{itemize}
    \item We introduce ViRaD, a vision-to-radar representation distillation framework that transfers per-point semantic features from a vision foundation model to 4D radar without radar annotations or camera input at inference.

    \item We propose a geometry-consistent distillation strategy that uses monocular metric depth to filter unreliable radar-to-image correspondences before feature transfer.

    \item We develop a point-preserving radar backbone that maintains point-level correspondence in feature extraction, enabling effective feature distillation and improved radar-only semantic segmentation across two datasets.
\end{itemize}

%% file: Sections/related_work.tex
\section{Related Work}
\label{sec:related_work}

\noindent{\textbf{VFM Distillation to LiDAR:}}
Vision-to-LiDAR distillation has emerged as an effective approach for learning point-cloud representations without dense 3D annotations. SLidR~\cite{sautier_image--lidar_2022} introduced image-to-LiDAR contrastive distillation using superpixel correspondences, while ScaLR~\cite{puy_three_2023} and Liu \etal{}~\cite{liu_segment_2023} extended this paradigm to vision foundation models for large-scale LiDAR representation learning and semantic segmentation. More recently, TOLiD~\cite{tolid2026} addresses the architectural mismatch between dense VFM tokens and sparse LiDAR features by constructing image-aligned LiDAR tokens and performing token-level distillation between compatible representations. Related approaches have also extended VFM supervision to open-vocabulary point-cloud segmentation~\cite{samet_igloss_2026}.
These methods demonstrate the effectiveness of visual supervision for LiDAR, but their assumptions do not directly transfer to radar. LiDAR provides substantially denser and more geometrically precise measurements, whereas 4D radar is considerably sparser and its projected image correspondences can be unreliable. These differences motivate a radar-specific formulation for per-point VFM distillation.

\noindent{\textbf{Pre-trained Radar Models:}}
Several works have explored pre-training radar models for downstream tasks.
Huang \etal{}~\cite{huang_towards_2025} pre-train a radar model for
3D occupancy prediction using LiDAR as ground truth. However, this approach is
limited by the availability of raw radar IQ data, which is not widely available in public datasets.
Furthermore, training to match LiDAR occupancy may discourage the model from utilizing
radar's unique sensing capabilities, such as detecting objects through occlusions and under adverse weather conditions.
Mishra \etal{}~\cite{mishra_scaling_2025} generate simulated radar data together with LLM-generated captions to train a model for occupancy prediction. While this approach can alleviate data scarcity, its effectiveness depends on the fidelity and diversity of the simulated radar data, which may not fully capture the range of conditions encountered in real-world driving.

%% file: Sections/method.tex
\section{Method}
\label{sec:method}

\begin{figure*}[t]
    \centering
    \includegraphics[width=0.75\linewidth]{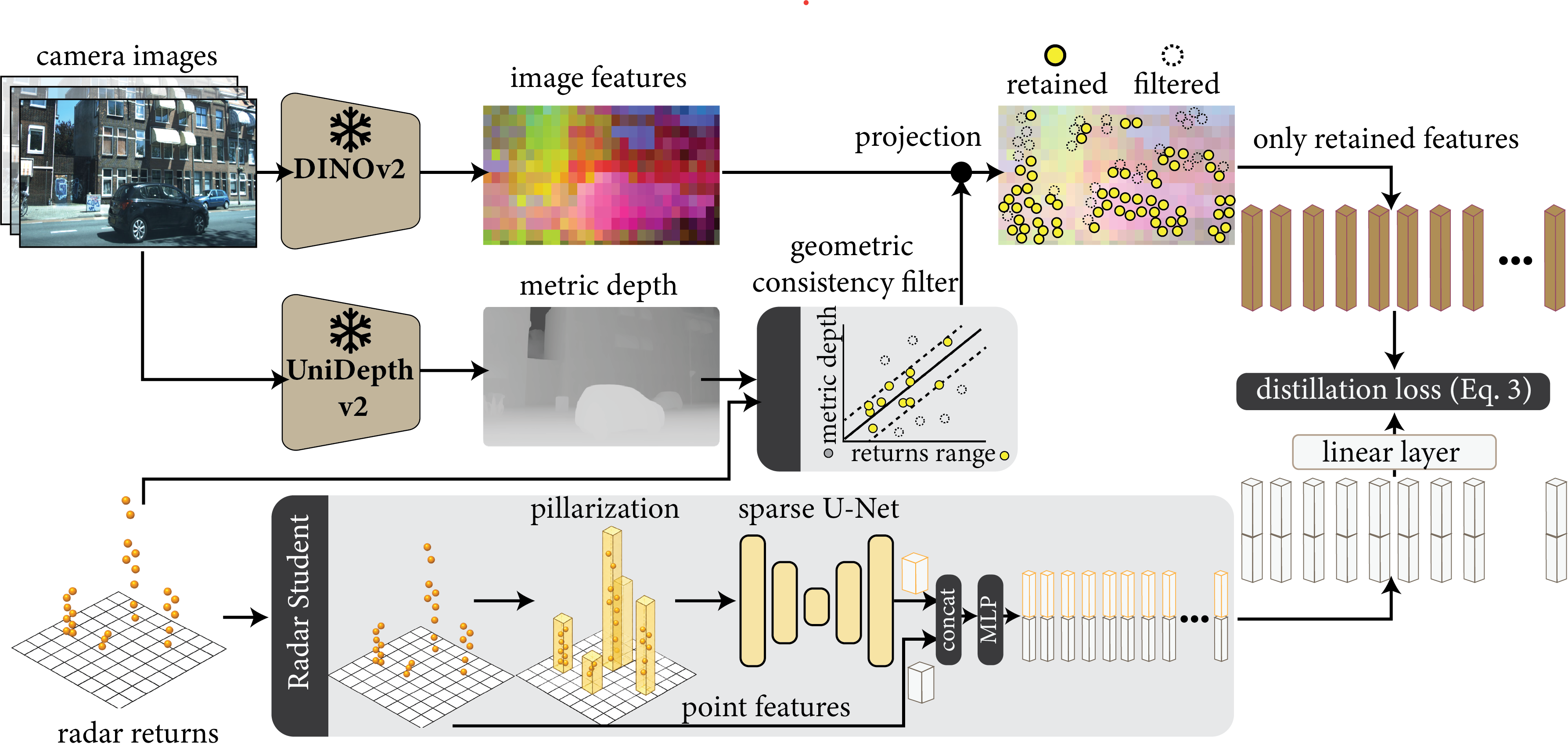}

    \caption{The \coolname{} pre-training pipeline. Frozen teachers supply dense image
features (DINOv2) and metric depth (UniDepth v2). The radar student pillarises
the camera-aligned cloud, processes it with a sparse 2-D U-Net, and fuses each
pillar's output with the pre-pooling point embedding to emit one feature per
return. Returns are projected into the image to retrieve candidate teacher
features, and the geometric consistency filter discards matches
whose camera-axis depth disagrees with the predicted depth. A linear layer maps the
filtered returns into the teacher's embedding dimension for the $\ell_2$
loss Eq.~\eqref{eq:distill}. Teachers, projection and filter are used only during
pre-training; the encoder is fine-tuned and deployed on radar alone. Best viewed in color.}
    \label{fig:virad}
  \vspace{-1em}

\end{figure*}

\subsection{Overview}
\label{sec:overview}

Given a radar point cloud \(R=\{r_i\}_{i=1}^{N}\), where each \(r_i\) is a radar return, and a synchronized image \(I\), we aim to learn a radar encoder that produces one feature per return and supports label-efficient per-point semantic segmentation. The encoder is pre-trained without radar annotations, using \(I\) only during training.
We learn this encoder by distilling a frozen vision teacher into the radar student, assigning each return the teacher feature at its projected image location. This point-to-pixel correspondence provides the cross-modal supervision, but is also the weakest link: \textit{a projected radar return need not correspond to the image region depicting the same physical surface}. \coolname{} therefore checks the geometric consistency of each candidate match before using it for distillation.

Figure~\ref{fig:virad} summarises the pipeline. The student encodes \(R\) into per-return features (Section~\ref{sec:method_student}); each return is projected into \(I\) to obtain a candidate visual target; correspondences inconsistent with monocular metric depth are discarded (Section~\ref{sec:method_filter}); and the remaining pairs are optimized with an \(\ell_2\) feature distillation loss. After pre-training, the vision teachers and geometric-consistency filter are removed, and the radar encoder is fine-tuned on radar labels only and deployed.

\subsection{Radar Student}
\label{sec:method_student}

Radar semantic segmentation commonly adopts architectures developed for LiDAR, such as sparse U-Nets and point transformers. However, radar point clouds are substantially sparser, provide radial velocity at each return, and have comparatively unreliable elevation estimates. Partitioning the vertical axis can therefore further fragment the representation across mostly empty cells and allow the least reliable spatial dimension to affect neighborhood construction.

\coolname{} adopts a sparse pillar backbone
\cite{shi_pillarnet_2022,lang_pointpillars_2019} that collapses the elevation
axis while retaining all in-range radar returns. Returns are assigned to pillars
using ground-plane coordinates and augmented with offsets from the pillar
centroid and geometric center to encode local spatial context
\cite{lang_pointpillars_2019}. Doppler measurements are resolved with respect
to point bearing so that radial velocity is represented consistently across
azimuths. A shared MLP embeds the point features, followed by channel-wise
max pooling to obtain a descriptor for each pillar. Pooling is dynamic, with
no occupancy cap, so all in-range returns contribute.

Because PillarNet was designed for dense LiDAR and produces a dense BEV feature
map, applying it directly to sparse radar would result in many empty cells. We therefore replace the dense FPN neck with a sparse
U-Net operating only on occupied cells, so computation scales with occupancy
rather than the full grid size.

Pillarization is lossy because all returns within a pillar share the same pooled
descriptor. Returns that differ only in height, RCS, or Doppler can therefore
become indistinguishable. To preserve point-level information, a parallel branch
carries each return's pre-pooling embedding beyond the U-Net. This embedding is
concatenated with the corresponding pillar feature, and a
final MLP produces one feature per radar return. The pillar feature provides
spatial context, while the per-point embedding preserves information lost during
pillarization.

Pillarization removes elevation and therefore a pillar has no unique image projection. Retaining each return's 3D position and feature enables the point-to-pixel correspondence in Section~\ref{sec:method_distillation}.

\begin{table}[b!]
\centering
\caption{Radar student configuration.}
\label{tab:student_config}
\begin{tabular}{ll}
\toprule
Input range (m) & $[0,51.2]\times[-25.6,25.6]\times[-3,2]$ \\
Pillar size & $0.16$\,m, $320\!\times\!320$ lattice \\
Point decoration & $16$ channels \\
Pillar MLP & $16\!\to\!32\!\to\!32$ \\
U-Net encoder & $32,64,128,256$ ($320^2\!\to\!20^2$) \\
U-Net decoder & $256\!\to\!128\!\to\!96\!\to\!96$ \\
Fusion MLP & $128\!\to\!96\!\to\!96$ \\
Output & $C_R = 96$ per return, $7.65$\,M params \\
\bottomrule
\end{tabular}
\vspace{-1em}
\end{table}

\subsection{Point-to-Pixel Distillation}
\label{sec:method_distillation}

The student is pre-trained with a frozen vision teacher $F_C(\cdot)$, which
consumes a downscaled image $\alpha I$ ($\alpha \in (0,1]$) at a working
resolution of $H \times W$. Its patch embeddings are reshaped to the spatial
grid and bilinearly upsampled, giving $F_I \in \mathbb{R}^{H \times W \times
C_C}$. The student $F_R(\cdot)$ encodes the radar cloud into one feature per
return, $F_R \in \mathbb{R}^{N \times C_R}$, and a single linear layer
$\mathcal{\psi}(\cdot)$ maps these to the teacher's embedding dimension. %
The linear mapping encourages the radar representation itself to align with the teacher embedding space.

Supervision is applied at the point level. The cameras and radars in each rig are
not perfectly aligned and exhibit only partial spatial overlap, so a
camera-aligned radar representation is first constructed by a two-stage merge and
reduce. Each sensor's cloud is transformed from its local frame to the ego frame
by that sensor's extrinsic and fused into a single cloud $P_{\text{unified}}$,
which is then transformed into the frame of camera $c$. Geometric augmentation is
applied to the point cloud but not to the image, so the recorded augmentation
rotation is de-applied at this stage. Each return $j$ is then projected to the
image plane and scaled to the teacher's working resolution,
\begin{equation}
\tilde{p}_j = \Pi\,[x_j;1], \quad
p_j = \alpha\!\left(\frac{\tilde{p}_{j,x}}{\tilde{p}_{j,z}},
\frac{\tilde{p}_{j,y}}{\tilde{p}_{j,z}}\right), \quad
d_j = \tilde{p}_{j,z},
\label{eq:projection}
\end{equation}
retaining only those in front of the camera and inside the image,
\begin{equation}
\mathcal{V} = \left\{ j \;\middle|\; d_j > 0,\; 0 \le p_{j,x} < W,\;
0 \le p_{j,y} < H \right\}.
\label{eq:visibility}
\end{equation}

Given sufficient radar coverage, this yields an aligned radar view for any camera
in the rig.
For each valid correspondence $j \in \mathcal{V}'$, the projected student
feature is defined as $s_j = \mathcal{\psi}(F_{R,j})$, while the teacher feature is
sampled at the nearest image location as
$t_j = F_I(\lfloor p_{j,y}\rfloor,\lfloor p_{j,x}\rfloor)$. The distillation objective minimizes the mean distance between their $\ell_2$-normalized features.
\begin{equation}
\mathcal{L}_{\text{distill}} = \frac{1}{|\mathcal{V}'|}
\sum_{j \in \mathcal{V}'} \left\| \hat{s}_j - \mathrm{sg}(\hat{t}_j)
\right\|_2 .
\label{eq:distill}
\end{equation}
Gradients therefore flow only into the student, and each return contributes its
own target rather than sharing one pooled over a region. This is what a per-point
segmentation head requires, but it also removes the averaging that would
otherwise dilute a mistaken match: every incorrect correspondence enters the
objective at full weight.
Section~\ref{sec:method_filter} defines the retained set $\mathcal{V}'$.

\subsection{Geometric Consistency Filtering}
\label{sec:method_filter}

\begin{figure}[t]
    \centering
    \includegraphics[width=0.90\linewidth]{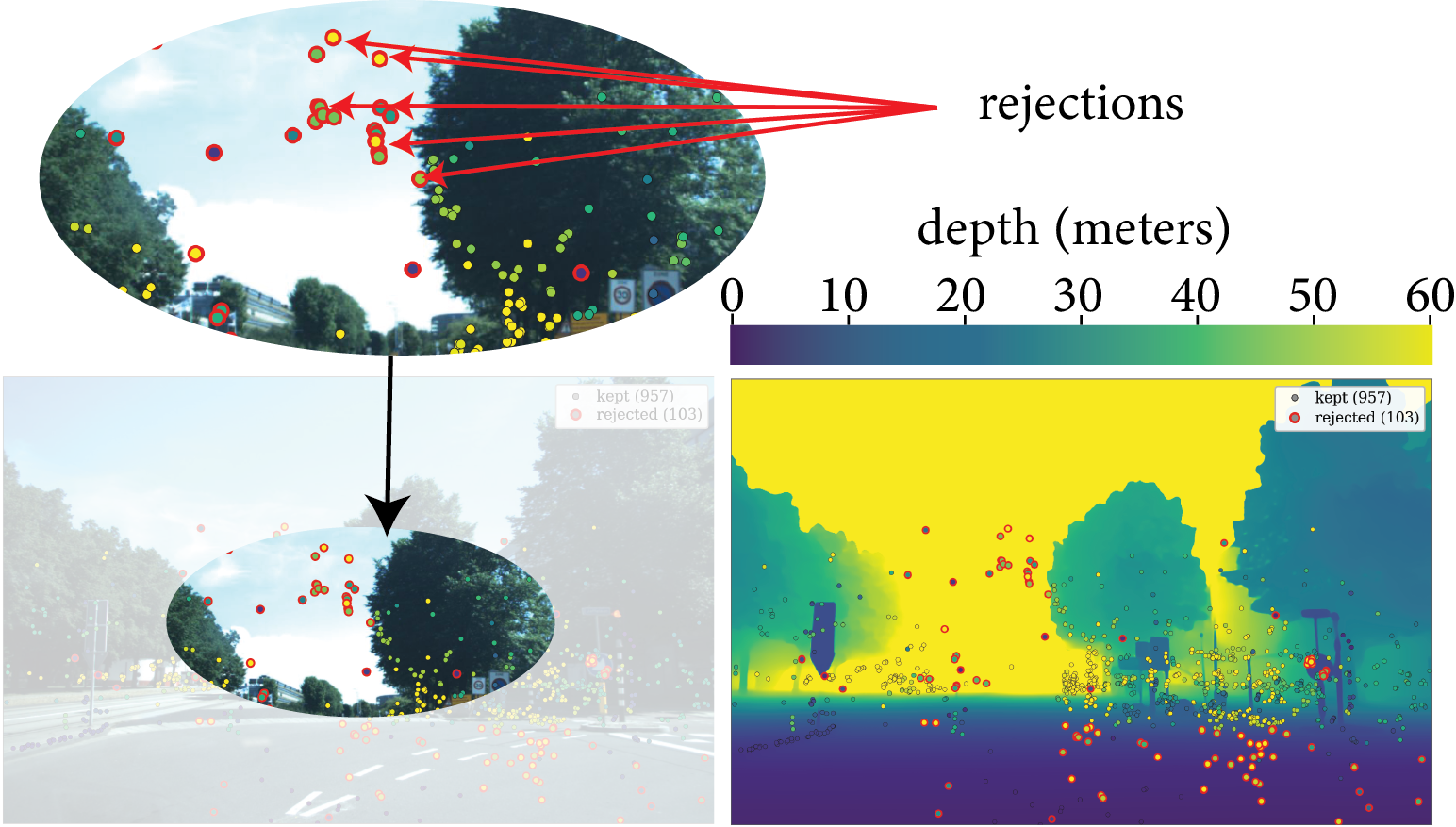}
    \caption{Geometric consistency filtering of camera-aligned radar points, on one
    View-of-Delft \cite{palffy_multi-class_2022} frame (1060 projected returns).
    (left)~returns on the camera image; (right)~the metric depth that
    UniDepth\,v2~\cite{piccinelli_unidepthv2_2025} predicts for the same view.
    In both, dropped points are outlined in red, and colored by their
    projected depth in the camera frame.}
    \label{fig:depth_filtering}
    \vspace{-1em}
\end{figure}

The supervision in Eq.~\eqref{eq:distill} assumes that the visual target $t_j$ depicts the surface producing radar return $j$. As discussed in Section~\ref{sec:introduction}, angular and elevation errors, multipath, and penetration can violate this assumption~\cite{singh_depth_2023}. Each incorrect correspondence then contributes directly to the per-point loss.

To reduce these correspondence errors, \coolname{} evaluates each projected radar return against an independent estimate of scene geometry. A frozen
UniDepth v2 model~\cite{piccinelli_unidepthv2_2025} predicts a metric depth map $D_{\mathrm{pred}}$ from the synchronized image. Metric depth allows the
predicted scene depth at each projected image location to be compared directly with the corresponding camera-axis depth. For each projected return $i$, the predicted depth is sampled at its projected image coordinate and compared with \rev{its camera-axis depth $d_i$ from Eq.~\eqref{eq:projection}. Both quantities are measured along the camera optical axis.}

\begin{equation}
\rev{\hat{d}_i} = \operatorname{bilinear}(D_{\mathrm{pred}}, \rev{p_i}). 
\end{equation}

Rather than assuming direct \rev{equality} between the two measurements, we model their relationship using a log-space affine fit,
\begin{equation}
    \log \rev{\hat{d}_i} = a \log \rev{d_i} + b ,
\end{equation}
where $a$ and $b$ are estimated robustly using Huber iterative reweighted least squares (IRLS). The log-space formulation accommodates range-dependent deviations between predicted depth and \rev{radar depth} while reducing the influence of large errors at distant points.
For each correspondence, we define the residual
\begin{equation}
    \rho_i = \log \rev{\hat{d}_i} - (a \log \rev{d_i} + b).
\end{equation}
The residual scale is estimated using the median absolute deviation,
\begin{equation}
    s = 1.4826 \cdot
    \operatorname{median}_i
    \left|
    \rho_i - \operatorname{median}(\rho)
    \right|.
\end{equation}

A correspondence is retained for distillation when its residual lies within $k$ robust standard deviations of the fitted relationship,
\begin{equation}
    \mathcal{V}' =
    \left\{
    i \in \mathcal{V}
    \mid
    |\rho_i| < ks
    \right\}.
\end{equation}
The resulting set $\mathcal{V}'$ is then used in the distillation objective of
Eq.~\eqref{eq:distill}.
\rev{Each camera view is fitted independently using $k=2$, Huber threshold 1.345, and five IRLS iterations. Views with fewer than 20 matches remain unfiltered; an epsilon stabilizes the scale, and empty retained sets contribute no loss.}
Rejected correspondences contribute no distillation loss; their radar returns remain available to pillarization and feature extraction. Figure~\ref{fig:depth_filtering} illustrates rejected matches.

Geometric consistency filtering is applied only during pre-training. The depth model, image projection, and filtering procedure are removed after pre-training, leaving a radar-only encoder for downstream fine-tuning and inference.

\subsection{Downstream Transfer}
\label{sec:method_transfer}

After pre-training, all components used exclusively for cross-modal supervision, including the linear projection $\psi(\cdot)$, vision teacher, image projection, and geometric consistency filter, are removed. Only the learned radar encoder is transferred to the downstream task. For semantic segmentation, a prediction head maps each per-return feature produced by the encoder to a semantic class prediction.

We evaluate the transferred representation under two protocols. In linear probing (LP), the pre-trained radar encoder is frozen and only a linear prediction head is trained on the per-return features, providing a direct measure of representation quality. In fine-tuning, the radar encoder and prediction head are optimized jointly using downstream annotations. Both protocols use radar input only.

%% file: Sections/experiments.tex
\section{Experiments}
\label{sec:experiments}

\subsection{Experimental Setup}
\label{sec:exp_setup}
\textbf{Datasets:} \coolname{} is pre-trained using synchronized radar-camera observations from View-of-Delft (VoD) \cite{palffy_multi-class_2022}, MAN TruckScenes \cite{fent_man_2024}, nuScenes \cite{caesar_nuscenes_2019}, and HeRCULES \cite{kim_hercules_2025}. These datasets span different radar configurations, point densities, sensor layouts, and driving environments. We construct the camera-aligned radar observations following Section \ref{sec:method_distillation}. Radar returns are first transformed into a common ego-frame and subsequently into the corresponding camera frame, with only returns projecting inside the camera field of view retained for distillation. Due to differences in sensor coverage, we use the four front-facing cameras from MAN TruckScenes, the front camera from nuScenes, and one stereo camera from HeRCULES. \rev{nuScenes uses ten ego-motion-compensated sweeps; VoD uses five accumulated scans. Pre-training uses training splits only: 105,122 TruckScenes, 59,431 nuScenes (every third frame), 29,167 HeRCULES, and 5,139 VoD frames, with HeRCULES and VoD repeated for balance.}

Downstream semantic segmentation is evaluated independently on VoD and MAN TruckScenes. Neither dataset provides native point-wise semantic labels for radar. Following the detection label based radar segmentation protocol used in MKFusion \cite{yang_mkfusion_2026}, radar returns contained within annotated 3D bounding boxes are assigned the corresponding object category, while unmatched returns are assigned to background. Box-derived labels can be ambiguous near object boundaries, and multipath returns may not originate from the object whose box contains them. %

\textbf{Student architectures:} Unless otherwise stated, \coolname{} denotes the proposed point-preserving sparse pillar student of Section \ref{sec:method}. To study whether the student representation affects vision to radar transfer, we additionally instantiate the same distillation framework with MinkUNet \cite{choy_4d_2019}. MinkUNet is selected as a meaningful conventional 3D sparse baseline rather than an arbitrary alternative: it is used extensively in VFM-to-LiDAR distillation, including ScaLR \cite{puy_three_2023}, and is also adopted as the sparse radar backbone in MKFusion. %

\textbf{Pre-training:} The proposed student contains 7.65 M trainable parameters and produces a 96-dimensional feature for every input radar return. We use a frozen DINOv2 ViT-L/14 \cite{oquab_dinov2_2024} teacher with 14 × 14 patches and 1024-dimensional features. Images are downscaled by $\alpha=0.2$, and the student features are mapped to the teacher dimension using the linear projection of Section \ref{sec:method_distillation}. Distillation is performed for 15 epochs using AdamW on four GPUs with a batch size of 8 per GPU, learning rate $2\times10^{-3}$, weight decay 0.03, and gradient clipping at an $\ell_2$ norm of 10. A 1000-iteration linear warm-up is followed by cosine annealing. Radar point cloud augmentation during pre-training is restricted to rotations within $\pm30^\circ$ to preserve radar-camera correspondence. DINOv2 and UniDepth v2 remain frozen throughout pre-training.

\textbf{Fine-tuning and evaluation:} The distillation projection is discarded after pre-training and a semantic segmentation head is attached to the radar backbone. The complete network is then fine-tuned using cross-entropy and Lovász-Softmax \cite{berman_lovasz-softmax_2018}, with PolarMix \cite{xiao_polarmix_2022}, random horizontal flipping, rotation within $\pm45^\circ$, and scaling within [0.95,1.05]. AdaBN \cite{li_revisiting_2016} is used to re-estimate target-domain BatchNorm statistics before fine-tuning. VoD is trained for 36 epochs with an initial learning rate of \(2\times10^{-3}\) reduced by 0.1 at epochs 24 and 32, while MAN TruckScenes is trained for 25 epochs using cosine decay. Inputs are range-filtered without limiting the number of retained radar returns. 

We report mean intersection-over-union (mIoU) and per-class IoU. Representation quality is evaluated through linear probing, where the radar backbone is frozen and only a linear classifier is optimized. Label efficiency is evaluated using 1\%, 10\%, 50\%, and 100\% of the downstream training annotations. \rev{All methods share fixed-seed random training-frame subsets. Validation data are excluded from pre-training, AdaBN, and fine-tuning.}

\subsection{Representation Quality and Label-Efficient Fine-Tuning}

Table \ref{tab:seg_results} summarizes linear probing (i.e., LP column) and fine-tuning performance across both evaluation datasets. The proposed \coolname{} representation achieves the strongest linear probing result on both VoD and MAN TruckScenes. Comparing the two distilled students also shows that the proposed sparse pillar representation generally transfers more effectively than MinkUNet, with the difference particularly pronounced on MAN TruckScenes. This supports the motivation for forming spatial context in the BEV plane while preserving individual radar return information for pointwise supervision.

\begin{table}[t]
\centering
\caption{\coolname{} Representation quality and label-efficient radar semantic segmentation.}
\label{tab:seg_results}
\footnotesize
\setlength{\tabcolsep}{7.9pt}
\begin{tabular}{lccccc}
\toprule
Method & LP & 1\% & 10\% & 50\% & 100\% \\
\midrule

\multicolumn{6}{l}{\textit{View-of-Delft}} \\
MinkUNet (scratch)
    & --- & 13.0 & 24.0 & 29.2 & 29.1 \\
Sparse pillar (scratch)
    & --- & 9.1 & 23.8 & 29.5 & 29.7 \\
\coolname{} w/ MinkUNet
    & 15.3 & \textbf{20.1} & 25.8 & 32.6 & 30.9 \\

\rowcolor{green!20}
\textbf{\coolname{}}
    & \textbf{16.7} & 19.8 & \textbf{26.9} & \textbf{32.7}
    & \textbf{32.6} \\

\midrule
\multicolumn{6}{l}{\textit{MAN TruckScenes}} \\
MinkUNet (scratch)
    & --- & 11.5 & 14.3 & 17.6 & 17.9 \\
Sparse pillar (scratch)
    & --- & 13.1 & 21.6 & 28.8 & 30.9 \\
\coolname{} w/ MinkUNet
    & 14.2 & 16.8 & 19.5 & 21.7 & 22.7 \\

\rowcolor{green!20}
\textbf{\coolname{}}
    & \textbf{16.8} & \textbf{20.2} & \textbf{25.4}
    & \textbf{32.3} & \textbf{33.9} \\

\bottomrule
\end{tabular}

\par\vspace{2pt}
\parbox{\columnwidth}{\scriptsize
mIoU (\%, $\uparrow$) using different fractions of downstream training
annotations. LP denotes linear probing with the pre-trained radar backbone
frozen. Scratch models are trained directly on the corresponding downstream
dataset. \coolname{} denotes the proposed sparse pillar student. Best result for each evaluation setting
and dataset is shown in bold.}
\end{table}

\begin{table*}[t]
\centering
\caption{Low-label radar semantic segmentation on MAN TruckScenes.}
\label{tab:truckscenes_lowlabel}
\scriptsize
\begin{tabularx}{\textwidth}{cl*{9}{>{\centering\arraybackslash}X}}
\toprule
Labels & Method
& Bkg.
& Car
& Truck
& Trailer
& Oth. Veh.
& Ped.
& Cone
& Sign
& mIoU \\
\midrule

1\%
& Sparse pillar (scratch)
& 96.7
& 19.4
& 15.3
& 11.4
& 0.0
& 0.9
& 0.0
& 0.0
& 13.1 \\

\rowcolor{green!20}
1\%
& \textbf{\coolname{}}
& \textbf{97.4}
& \textbf{43.0}
& \textbf{31.9}
& \textbf{30.9}
& 0.0
& \textbf{6.7}
& 0.0
& \textbf{12.1}
& \textbf{20.2} \\

\midrule

10\%
& Sparse pillar (scratch)
& 97.3
& 43.5
& 31.2
& 30.9
& 9.0
& 6.0
& 8.1
& 11.3
& 21.6 \\

\rowcolor{green!20}
10\%
& \textbf{\coolname{}}
& \textbf{97.8}
& \textbf{49.5}
& \textbf{38.4}
& \textbf{37.8}
& \textbf{22.6}
& \textbf{8.4}
& \textbf{9.1}
& \textbf{15.6}
& \textbf{25.4} \\

\bottomrule
\end{tabularx}

\vspace{2pt}
\begin{minipage}{\textwidth}
\scriptsize Per-class IoU and mIoU (\%, $\uparrow$) using limited downstream annotations. Bus, motorcyclist, and bicyclist are omitted from the class-wise breakdown because all compared models obtain 0.0 IoU for these classes at both label fractions; they remain included in the reported mIoU. Best result for each displayed class and label fraction is shown in bold.
\end{minipage}
\end{table*}

\begin{table*}[t]
\centering
\caption{Comparison with state-of-the-art radar semantic segmentation methods on View-of-Delft that use radar during inference.}
\label{tab:vod_sota}
\scriptsize

\setlength{\tabcolsep}{6.0pt}

\begin{tabular}{lcccccccccccc@{\hskip 1.0em}c}
\toprule
Method
& Params. (M)
& Background
& Car
& Pedestrian
& Cyclist
& Bike
& \makecell{Bicycle rack}
& Moped
& Rider
& Motor
& Truck
& \makecell{Ride (other)}
& mIoU \\
\midrule

\multicolumn{14}{l}{\textit{Supervised}} \\

STA-Net \cite{zhang_spatial_2024} & 7.4 
& 82.5 & 20.2 & 32.2 & 16.8 & 5.5 & 8.9 & 0.5 & 13.3 & 0.0 & 0.0 & 2.5 & 16.6 \\

PointNet++ \cite{qi_pointnet_2017} & 1.0
& 87.4 & 35.1 & 47.9 & 25.1 & 4.6 & 22.6 & 0.0 & 14.0 & 0.0 & 6.2 & 0.0 & 22.1 \\

RadarGNN \cite{fent_radargnn_2023} & 0.5
& 86.5 & 43.5 & 47.3 & 32.5 & 8.2 & 18.0 & 1.9 & 20.1 & 1.7 & 0.0 & 0.0 & 23.6 \\

Cylinder3D \cite{zhu_cylindrical_2021} & 55.9
& 88.5 & 50.1 & 50.3 & 33.8 & 7.9 & 13.3 & 3.4 & 17.3 & 2.0 & 24.1 & 2.6 & 26.7 \\

SPVCNN \cite{tang_searching_2020} & 21.8
& 89.3 & 58.2 & 54.4 & 37.0 & 6.2 & 19.8 & \textbf{5.6} & 25.1 & 3.5 & 0.5 & 0.7 & 27.3 \\

MinkUNet \cite{choy_4d_2019} & 21.7
& 89.0 & 55.1 & 52.8 & \textbf{39.6} & 6.7 & 19.1 & 4.1 & 23.2 & \textbf{4.1} & 25.4 & 0.7 & 29.1 \\

PTv2 \cite{wu_point_2022} & 12.8
& \textbf{95.1} & \textbf{62.9} & \textbf{54.8} & 38.7
& \textbf{11.9} & \textbf{26.6} & 2.3 & \textbf{27.5}
& 1.0 & 6.0 & 0.3 & 29.7 \\

PTv3 \cite{wu_point_2024} & 46.2
& 92.2 & 59.0 & 54.0 & 37.9 & 5.2 & 19.1 & 1.6 & 24.4
& 0.0 & 36.9 & \textbf{10.8} & 30.0 \\
RaSS \cite{zhang_rass_2025} & 55.9
& 89.5 & 46.7 & 50.5 & 30.4 & 10.2 & 16.0 & 5.1 & 24.8
& 0.0 & \textbf{60.3} & 0.0 & 30.3 \\

MKFusion \cite{yang_mkfusion_2026} & 21.7 
& 89.5 & 57.2 & 53.8 & 38.3 & 7.2 & 21.6 & 3.5 & 26.9 & 0.3 & 58.2 & 0.6 & 32.5 \\

2DPASS \cite{yan_2dpass_2022} & 45.6
& 89.0 & 52.8 & 51.9 & 34.9 & 8.6 & 20.8 & 3.6 & 26.3 & 0.0 & 19.8 & 1.5 & 28.1 \\

\midrule

\multicolumn{14}{l}{\rev{\textit{Self-supervised pre-training + supervised fine-tuning}}} \\

\rowcolor{green!20}
\textbf{\coolname{}} (Ours) & 7.7
& 89.1 & 57.3 & 53.0 & 35.4 & 8.4 & 25.1 & 1.1 & 25.5
& 3.9 & 59.7 & 0.5 & \textbf{32.6} \\

\bottomrule
\end{tabular}%

\par\vspace{2pt}
\parbox{\textwidth}{\centering\scriptsize
Per-class IoU and mIoU (\%, $\uparrow$).
Best result in each column is shown in bold. Results of existing methods are quoted from \cite{yang_mkfusion_2026}.}
\end{table*}

The benefit of pre-training is most evident when radar annotations are limited. With 50\% of the labels, \coolname{} reaches 32.7 mIoU on VoD and 32.3 mIoU on MAN TruckScenes, exceeding the corresponding sparse pillar models trained from scratch using the complete labeled training sets, which obtain 29.7 and 30.9 mIoU. Similar gains are observed at 1\% and 10\% supervision, indicating that the transferred visual representation reduces dependence on radar-specific labels.%

We further examine the low-label regime on MAN TruckScenes in Table \ref{tab:truckscenes_lowlabel}, where the effect is particularly pronounced. The gains extend across foreground categories including car, truck, trailer, pedestrian, and traffic sign, rather than arising only from the background class.

\subsection{Comparison with State-of-the-Art Methods}
Tab. \ref{tab:vod_sota} compares \coolname{} with existing fully supervised semantic segmentation methods on VoD. \coolname{} achieves the highest mIoU of 32.6 while using only 7.7M parameters. This is competitive with substantially larger models such as PTv3 and RaSS, which use 46.2M and 55.9M parameters, respectively. Although \coolname{} does not achieve the best IoU for individual classes, its strong overall performance indicates a well balanced radar representation rather than gains concentrated on specific categories.

\begin{figure}[]
    \centering
    \includegraphics[width=0.9\linewidth]{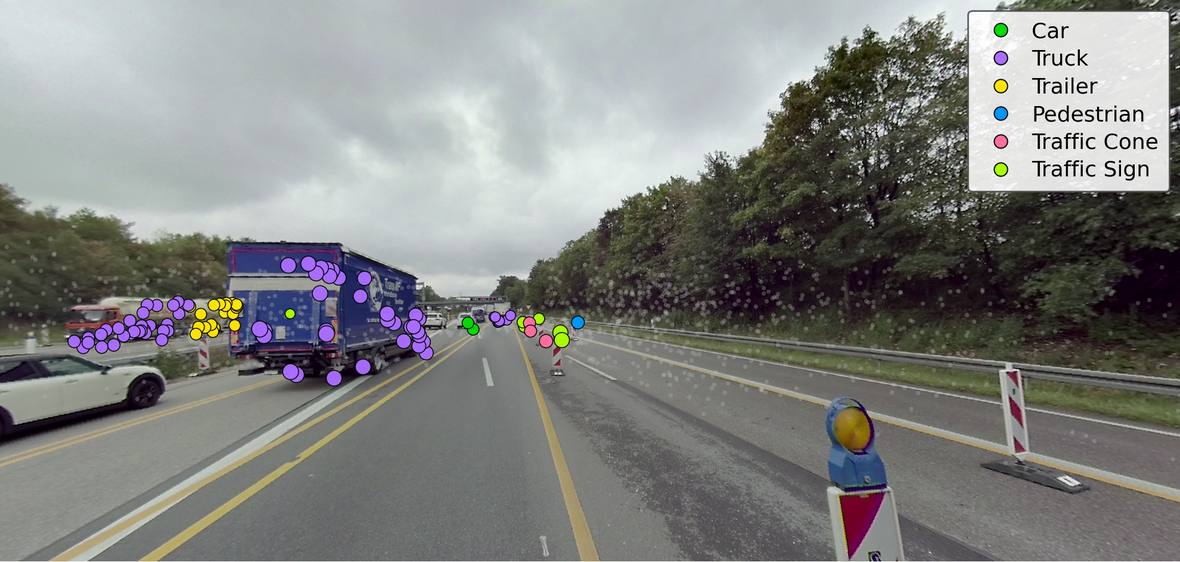}
    \caption{Qualitative radar-only segmentation on a MAN TruckScenes
    \cite{fent_man_2024} highway
    scene. Per-point predictions of the fine-tuned (radar-only) \coolname{} 
    student are projected onto the synchronized camera image.
    Background points are shown in grey, while foreground
    points are colored by predicted class.}
    \label{fig:qualitative}
\vspace{-1em}

\end{figure}

A qualitative MAN TruckScenes example is shown in Figure \ref{fig:qualitative}. \coolname{} separates adjacent parts of an articulated vehicle, including a truck and its trailer, and predicts semantic classes for objects represented by relatively few radar returns. The synchronized image is used only for visualization; inference is performed using radar alone.

\subsection{Effect of Geometric Consistency}
\label{sec:geometric_consistency}
Table \ref{tab:geom_consistency} provides a diagnostic comparison rather than a systematic pre-training scale study. Direct VFM distillation on VoD achieves 27.8 mIoU, while multi-dataset pre-training improves this to 29.1 mIoU, still below the 29.7 mIoU supervised baseline. This suggests that greater pre-training diversity alone does not resolve unreliable radar-image correspondence. Applying the proposed geometric consistency filter in the same multi-dataset setting raises performance from 29.1 to 32.6 mIoU, reversing negative transfer and supporting the role of reliable correspondence in VFM-to-radar transfer.

\begin{table}[t]
\centering
\caption{Effect of geometric consistency on vision-to-radar distillation.}
\label{tab:geom_consistency}
\footnotesize
\setlength{\tabcolsep}{6pt}
\begin{tabular}{lccc}
\toprule
Pre-training setting
& Pre-training data
& \makecell{Geometric\\consistency}
& mIoU \\
\midrule
Supervised from scratch
& ---
& ---
& 29.7 \\

Direct VFM distillation
& VoD
& \xmark
& 27.8 \\

Direct VFM distillation
& Multi-dataset
& \xmark
& 29.1 \\

\rowcolor{green!20}
\textbf{\coolname{}}
& Multi-dataset
& \cmark
& \textbf{32.6} \\
\bottomrule
\end{tabular}

\par\vspace{2pt}
\parbox{\columnwidth}{\scriptsize
mIoU (\%, $\uparrow$) on View-of-Delft. The multi-dataset setting uses
the complete pre-training mixture described in Sec.~IV-A.}
\vspace{-1em}

\end{table}

Figure~\ref{fig:depth_filtering} shows projected radar returns in implausible image regions, including the sky. Rejecting these correspondences illustrates why calibration and projection alone do not ensure reliable visual supervision.

%% file: Sections/conclusion.tex
\section{Conclusion}
\label{sec:conclusion}
We presented \coolname{}, a framework for distilling vision foundation model features into 4D radar at per-point granularity. Geometric consistency filtering mitigates unreliable visual supervision, improving radar-only semantic segmentation and label efficiency on View-of-Delft and MAN TruckScenes. This supports robot intelligence through cross-sensor learning during training and radar-only perception at deployment. Future work will explore other backbones, vision teachers, and downstream tasks.